\pdfoutput=1
\documentclass[3p,times,nonatbib]{elsarticle}
\usepackage[T1]{fontenc}
\usepackage[utf8]{inputenc}
\usepackage{lmodern}
\usepackage{textcomp}
\usepackage{amsmath,amssymb}
\usepackage{graphicx}
\usepackage{booktabs}
\usepackage{tabularx}
\usepackage{array}
\usepackage[labelfont=bf,labelsep=period,font=small]{caption}
\usepackage{listings}
\usepackage[most]{tcolorbox}
\usepackage{url}
\usepackage[hidelinks]{hyperref}
\usepackage{microtype}
\newcounter{fbox}
\newtcolorbox{forgebox}{breakable, enhanced, colback=white, colframe=black!55,
  boxrule=0.5pt, arc=0pt, left=6pt, right=6pt, top=4pt, bottom=4pt,
  fontupper=\small, before skip=10pt, after skip=10pt}

\usepackage[nosort,compress]{cite}

\makeatletter\def\ps@pprintTitle{\let\@oddhead\@empty\let\@evenhead\@empty\def\@oddfoot{\hfil\thepage\hfil}\let\@evenfoot\@oddfoot}\makeatother

\begin{document}

\begin{frontmatter}

\title{ForgeLM: a solver-grounded language model for steel frame design}

\author[a]{Mingyu Li}
\author[a]{Ruda Zhang\corref{cor1}}
\cortext[cor1]{Corresponding author. \textit{E-mail address:} \href{mailto:rudaz@uh.edu}{rudaz@uh.edu}}

\affiliation[a]{organization={Department of Civil and Environmental Engineering, University of Houston},
  addressline={Houston, TX 77204},
  country={USA}}

\begin{abstract}
Language-model design agents can return a structural design that fails the code check with no sign that it does. Borrowing the world-model idea from model-based reinforcement learning, we fine-tune an 8B language model on finite-element results to predict, before any analysis, whether a planar steel frame under one load combination passes the code check, which provisions it fails and which member governs. We test this checker in two roles on a benchmark of 479 problems over four design tasks, which will be released with the finite-element engine. As a reviewer of a general-purpose language model's designs, it raises the share delivered compliant on every task, by 12 to 28 percentage points. As the acceptance test of a search that removes steel without any solver result, it returns frames lighter than direct generation and nearer an optimiser reference weight, at some loss of compliance. The checker's predictions stay calibrated inside a measured range of the training distribution; beyond it, the checker still ranks designs but its predicted utilisations lose calibration. A learned code check can thus screen designs while they are formed, with the solver confirming the final design once.
\end{abstract}


\end{frontmatter}

\section{Introduction}\label{sec:1}
Language models are entering structural engineering workflows quickly. Recent systems couple commercial models to provision retrieval, multi-agent decomposition, numerical scripting and finite-element solvers, and apply them to question answering, code retrieval, member design and complete structural design \cite{r1,r2,r3,r4,r5,r6,r7}. These systems retrieve provisions, call tools and read the output of analyses.

A more basic question remains open: before an external solver has returned anything, can a design agent judge reliably what its own decisions will do to the structure? Using a solver and predicting one are different competences. A plausible section change or topology edit can move the load path, change which member governs or redistribute interstorey drift, and the text of the design hides which of these has happened. A model may therefore produce a structure that looks reasonable yet fails, or degrade a feasible one during revision, with nothing to signal the problem. We call this a silent failure.

\begin{figure}[!htbp]
\centering
\includegraphics[width=\textwidth,height=0.82\textheight,keepaspectratio]{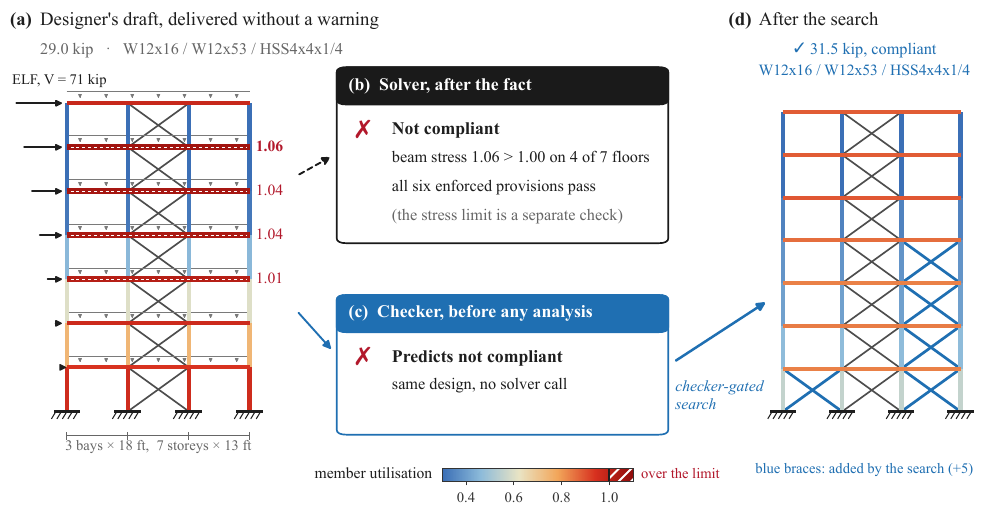}
\caption{One held-out problem, end to end: benchmark item q0000c, the frame Section~\ref{sec:4.5} follows through every configuration. (a) the designer's direct generation, delivered without a warning: fixed bases, uniform gravity load on every beam and equivalent lateral forces; members are coloured by utilisation, and the four beams over their stress limit carry their ratios. (b) the solver's verdict, obtained afterwards for scoring only; the stress limit of the design brief is checked separately from the six enforced provisions. (c) the checker's verdict on the same design, made before any analysis. (d) the design the checker-gated search returns, on the same colour scale, with the braces it added in blue. Sections are beam / column / brace.}\label{fig:1}
\end{figure}

Figure~\ref{fig:1} is one such case, and the model that fails is our own. Asked for a seven-storey braced frame, our designer delivers a 29.0 kip design with no warning attached, and the solver puts its beams over their limit on four of the seven floors, worst at 1.06. The beams fail the H1-1 interaction limit that the design brief states. That limit needs an analysis, so a hand check in closed form would accept this design. Our checker, given the same design and no analysis, predicts non-compliance, and a search guided by the checker returns a 31.5 kip frame that the solver scores compliant. The extra 2.5 kip is the repair: five more braced cells.

In model-based reinforcement learning an agent learns a model of its environment and plans inside it, so that it needs the real environment less often \cite{r59,r60,r45,r27,r28,r29}. The code-checking analysis of a design is such an environment: the state is a complete design, an action is an edit, the observation is what the analysis reports, and the reward is compliance at minimum weight. A language model can propose the edits, and what it lacks is the analysis output that the solver would return. The natural test is therefore the one that literature uses, in which the agent plans inside the learned model with the real environment withheld and the real environment scores the plan afterwards.

In this paper a \textit{world model} is a learned model of what an environment will report, consulted in place of the environment. Applying an edit to a design is deterministic bookkeeping. What has to be learned is what the analysis would then report. That learned model is the checker, queried one step at a time inside a bounded loop that ends with one real check. For a structural reader the arrangement is simple: the checker stands in for the analysis while the design is being formed, and the solver scores the finished design once.

We build a validated finite-element environment for planar steel frames whose clause set enforces six provisions, three of them AISC 341-16 seismic detailing rules, and freeze a 479-item benchmark over four design tasks: strength-governed braced frames, drift-governed braced frames, unbraced moment frames, and bracing retrofit of an existing frame with its beams and columns frozen. On that foundation we train two roles as two adapters on one Qwen3-8B base \cite{r67}, following the model-based agents that keep the policy and the world model apart \cite{r45,r46,r47}. A designer proposes complete frames, and a checker, trained on the solver's response values, its governing member and storey, and the effect of an edit, serves as the acceptance test of a search that removes steel without any solver result. We call the system of the two adapters, the environment and the search ForgeLM.

The main line of the paper is that one learned prediction, made before any analysis, serves two uses. As a reviewer of a general-purpose language model's designs, the checker chooses which candidate to deliver or tells the model what to revise, and on every task more of the delivered designs comply. As the acceptance test of a search that receives no solver result, it lets the search return lighter frames than the designer's direct generation, at a lower compliance, inside an envelope of the training distribution that we map one design quantity at a time.

The paper makes four contributions.

\begin{enumerate}
\item A solver-grounded checker for steel frame design, built as a world model of the code-checking analysis. General-purpose LLMs predict the outcome of an analysis poorly before it is run, and a trained checker closes most of that gap where it is measured (Section~\ref{sec:5.1}).
\item The checker as a reviewer. Given a general-purpose LLM's drafts, it raises the share delivered compliant on all four tasks, both when it selects among the LLM's candidates and when it tells the LLM what to revise (Section~\ref{sec:5.2}).
\item The checker as a search's acceptance test, with a measured envelope. With no analysis fed back, the search returns compliant frames near an optimiser reference and more than doubles the share of compliant bracing retrofits (Section~\ref{sec:5.3}). The cost is lower compliance than direct generation on the sizing tasks, and a utilisation margin on the checker's prediction is what keeps its designs compliant. Pushing one design quantity at a time out of the training range locates the envelope over which the predictions stay calibrated, and it points to yield strength, held constant in training and absent from the design brief, as the variable behind about half of the false acceptances on three published frames (Section~\ref{sec:5.4}).
\item A frozen benchmark for code-checked steel frame design. forgelm-bench holds 479 problems over four design tasks with optimiser-mined reference designs, and will be released with the validated finite-element engine and clause set (Section~\ref{sec:3}).
\end{enumerate}

\section{Related work}\label{sec:2}
\subsection{Language models, optimisation and reinforcement learning for frame design}\label{sec:2.1}
A growing literature couples commercial language models to engineering knowledge and tools, including provision retrieval, multi-agent decomposition, scripted calculation and direct control of analysis packages \cite{r1,r2,r3,r4,r5,r6,r7,r36,r37,r38}. The closest work \cite{r1} is a multi-agent framework for code-compliant reinforced-concrete design. One recent paper fine-tunes a language model for compliance against building regulations \cite{r69}, the same metric applied to prose rules instead of analysis output, and another instruction-tunes one for building code analysis \cite{r76}. In earlier work, a fine-tuned 8B model ranked the storey drifts of planar steel frames described in text \cite{r75}; here the model predicts the full code check, provision by provision, and is used inside design. Another wraps a multi-agent designer in a repair loop driven by an external finite-element verifier and raises compliance from 56.8\% to 98.6\% on 44 parametric cases \cite{r70}. That work puts the solver inside the loop, whereas we withhold it and measure what the model can carry alone.

The generator-and-critic architecture these systems share is argued for on principle in \cite{r73}. That paper holds that the critics carrying correctness guarantees must be sound external verifiers, because language models neither plan nor verify reliably \cite{r25,r26}. The solver-gated search of every table here uses such a verifier and serves as the comparator the learned checker is measured against. StructureClaw benchmarks whether a model can carry out structural workflows with executable checks \cite{r74}, while our question is whether an output can be trusted before the solver has run. Compared with these works, this paper adds two things: seismic detailing provisions in the clause set, and a search with the solver taken out of the loop.

Three decades of metaheuristic frame sizing under code constraints \cite{r8,r9,r10,r11,r12,r13,r14,r15,r16} cost thousands to tens of thousands of analyses per frame \cite{r17,r18}, so we report cost as the number of analyses. A reinforcement-learning line sizes code-compliant discrete members \cite{r19,r20,r21,r22,r23,r24}. Both act with the solver in the loop. Learned surrogates have also guided frame sizing directly: a graph neural network that simulates the analysis drives member selection \cite{r78}, and a feedforward network guides a Monte Carlo tree search for planar steel frames \cite{r77}. Unlike the surrogates of that literature \cite{r61}, our checker reads a design brief and a design as text, is queried on a language-model designer's own drafts, and is judged on what the search it gates returns.

\subsection{Learned environment models and evaluation without tool access}\label{sec:2.2}
Learning an action-conditioned model of an environment and planning inside it is a mature framework \cite{r59,r60,r45,r27,r28,r29}. Because next-token accuracy can coexist with an incoherent model of the environment \cite{r65}, every claim below is checked against the solver on the states that planning produces. Recent language-model agents apply the same shape \cite{r46,r47,r48,r49} and still execute their chosen action in the real environment. Closest to our use, a fine-tuned model predicts test reports in place of executing software \cite{r79}. We inherit three conventions from this line. The policy and the world model are separate parameters, here two LoRA adapters \cite{r64} on one base \cite{r50}, and a plan is kept away from where the model is unreliable \cite{r62,r63}, which the utilisation margin \ensuremath{\tau} of Section~\ref{sec:4.3} does with one number. A model queried on states its corpus never covered is retrained on solver-labelled states that a planner visits, in the spirit of DAgger \cite{r51,r52}. We also evaluate what a model knows without tool access \cite{r25,r26,r53,r54,r55}. Two results bound what a compact model can be asked for \cite{r30,r31}, which is why we ask an 8B model for a judgement about a design instead of the script that would analyse it.

\section{Testbed and benchmark}\label{sec:3}
\subsection{Four design tasks}\label{sec:3.1}
Every problem is a planar steel frame sized from a frozen catalogue with \textit{F}\textsubscript{y} = 50 ksi, fixed bases, uniform gravity load on every beam, and an equivalent-lateral-force distribution over the storeys. Sections are assigned under one of three groupings: one section per member type (coarse), one per pair of storeys (medium) or one per storey (fine). The exponent \textit{k} of the ASCE 7-16 \cite{r34} lateral-force distribution is drawn from 0.7, 1.0 and 1.4 and is not stated in the design brief, so which storey governs is a hidden parameter. The code admits \textit{k} from 1 to 2, and the supplement restates every headline on the admissible strata (Supplementary S7).

Each design brief names the drift and stress limits and leaves the enforced provisions unstated. The four tasks are different design problems, and the unbraced task departs furthest, because lateral stiffness comes from the flexural stiffness of the whole frame instead of from brace areas. Tables~\ref{tab:1} and~\ref{tab:2} describe the tasks and the frozen benchmark, and the admission rules are in Supplementary S2.

\begin{table}[!htbp]
\caption{The four design tasks. Every task uses the same solver, catalogue and clause set. The columns state what changes.}\label{tab:1}
\footnotesize
\setlength{\tabcolsep}{3.5pt}
\begin{tabularx}{\linewidth}{@{}>{\hsize=0.789\hsize\raggedright\arraybackslash}X>{\hsize=1.273\hsize\raggedright\arraybackslash}X>{\hsize=1.105\hsize\raggedright\arraybackslash}X>{\hsize=0.946\hsize\raggedright\arraybackslash}X>{\hsize=0.888\hsize\raggedright\arraybackslash}X@{}}
\toprule
task & frame & what binds (measured on the benchmark references) & design variables & objective \\
\midrule
strength & braced dual system, 4--12 storeys, drift limit \textit{h}/300--\textit{h}/400 & member stress on 91 of 144 items & sections of every group, bracing topology & minimum weight \\
drift & braced dual system, 8--12 storeys, drift limit \textit{h}/500--\textit{h}/800 & drift or mixed on 85 of 144 & sections, bracing topology & minimum weight \\
unbraced & moment frame, no bracing available, 4--12 storeys & drift on 138 of 144 & sections of every group & minimum weight \\
retrofit & drift-family frame with beams and columns \textbf{frozen}, failing on stiffness as given & drift violated as given; stress at 34 of 41 references & bracing only: add, resize or remove braces & minimum \textbf{added} brace steel \\
\bottomrule
\end{tabularx}
\end{table}
\begin{table}[!htbp]
\caption{The benchmark, forgelm-bench (479 items). It was frozen before any model reported here was scored on it.}\label{tab:2}
\scriptsize
\setlength{\tabcolsep}{3.5pt}
\begin{tabularx}{\linewidth}{@{}>{\hsize=0.966\hsize\raggedright\arraybackslash}X>{\hsize=1.101\hsize\raggedright\arraybackslash}X>{\hsize=0.866\hsize\raggedright\arraybackslash}X>{\hsize=0.569\hsize\raggedright\arraybackslash}X>{\hsize=1.322\hsize\raggedright\arraybackslash}X>{\hsize=1.111\hsize\raggedright\arraybackslash}X>{\hsize=1.065\hsize\raggedright\arraybackslash}X@{}}
\toprule
task & items & storeys & bays & grouping (coarse / medium / fine) & storey band (\ensuremath{\leq}8 / 9--11 / 12) & with reference \\
\midrule
strength & 144 & 4--12 & 2--4 & 48 / 48 / 48 & 72 / 57 / 15 & 144 \\
drift & 144 & 8--12 & 2--4 & 48 / 48 / 48 & 45 / 87 / 12 & 144 \\
unbraced & 144, of which 102 reported & 4--12 & 2--4 & 34 / 34 / 34 & 30 / 57 / 15 & 102 \\
retrofit & 47 & 8--12 & 2--4 & 47 / -- / -- & 15 / 28 / 4 & 41 \\
\bottomrule
\end{tabularx}
\par\smallskip{\footnotesize\noindent \textit{Note to Table~\ref{tab:2}.} On drift, a 36-item development subset chose when to stop designer training, and the other 108 items form the test split. Unbraced results use the 102 items that do not appear in the checker's training corpus; the other 42 do. Retrofit has 47 items, 41 of them with a fixed-member reference. The margin \ensuremath{\tau} came from a sweep over 71 drift problems, 35 of them test items, and the checker checkpoint was chosen on all 144 drift items.\par}
\end{table}
\subsection{Structural system, analysis solver and clause set}\label{sec:3.2}
Frames are analysed with a planar second-order model built on OpenSees, with elastic beams and columns and yielding Steel01 braces, in the manner of the automated seismic-design platforms built for steel moment frames \cite{r39}. Designs are checked against AISC 360-16 \cite{r32} for member strength, selected AISC 341-16 \cite{r33} detailing provisions, a per-problem interstorey-drift limit (\textit{h}/300 to \textit{h}/800, stated in the design brief), and the ASCE 7-16 \cite{r34} stability limit. Gravity is a uniform member load on every beam, so beams carry mid-span moment. In what follows, the solver means this analysis together with its clause check. The member checks assume flexural members braced within \textit{L}\textsubscript{p} and leave out web shear and the out-of-plane buckling of X-braces at their crossing, simplifications Section~\ref{sec:6} lists with the others.

The load case is a single combination carrying the factored gravity of ASCE 7-16 Combination 2 with the full seismic load, and second-order effects rest on a P-delta geometric transform. Beam-to-column joints are fully restrained throughout, which puts the strong-column-weak-beam provision in force inside a braced bay as well as outside one. The design brief names the connection type only in the moment-frame task.

Six provisions are enforced, so a design failing any of them is non-compliant, and two more are reported alongside them (Table~\ref{tab:3}). All six are live constraints, each violated by a substantial share of designs drawn uniformly from the catalogue, and on the designs this pipeline returns strong-column-weak-beam is the one that binds (Supplementary S1).

\begin{table}[!htbp]
\caption{The implemented clause set.}\label{tab:3}
\footnotesize
\setlength{\tabcolsep}{3.5pt}
\begin{tabularx}{\linewidth}{@{}>{\hsize=0.301\hsize\raggedright\arraybackslash}X>{\hsize=0.780\hsize\raggedright\arraybackslash}X>{\hsize=1.770\hsize\raggedright\arraybackslash}X>{\hsize=1.149\hsize\raggedright\arraybackslash}X@{}}
\toprule
id & clause & expression as implemented & closed form in the design? \\
\midrule
P2 & AISC 341-16 F2.5b & \textit{KL}/\textit{r} \ensuremath{\leq} 200 on every brace & \textbf{yes}, storey height and bay width \\
P3 & AISC 341-16 E3.4a & \ensuremath{\Sigma}\textit{Z}\textsubscript{c}(\textit{F}\textsubscript{y} \ensuremath{-} \textit{P}\textsubscript{uc}/\textit{A}\textsubscript{g}) / (\textit{n}\ensuremath{\cdot}\textit{Z}\textsubscript{b}\textit{F}\textsubscript{y}) \ensuremath{>} 1.0 & \textbf{yes}, \textit{P}\textsubscript{uc} from storey gravity over column lines \\
P4 & ASCE 7-16 12.8.7 & \ensuremath{\theta} = \textit{P}\textsubscript{x}\ensuremath{\Delta} / (\textit{V}\textsubscript{x}\textit{h}\textsubscript{sx}) \ensuremath{\leq} 0.5/(\ensuremath{\beta}\textit{C}\textsubscript{d}), with \ensuremath{\beta} = 1 and \textit{C}\textsubscript{d} = 5.5 taken as fixed constants rather than derived per design & no, needs storey drift \\
P5 & ASCE 7-16 T12.3-2 T4 & a braced panel requires a braced panel beneath it & \textbf{yes}, pure topology \\
P6 & IBC 2018 T1604.3 \cite{r35} & live-load mid-span deflection \ensuremath{\leq} \textit{L}/360 & no, needs the analysis \\
P7 & AISC 341-16 F1.5b & \textit{KL}/\textit{r} \ensuremath{\leq} 4\ensuremath{\surd}(\textit{E}/\textit{F}\textsubscript{y}) on chevron braces & \textbf{yes}, tighter limit, same arithmetic \\
R1, R2 & ASCE 7-16 T12.3-2 T1a/1b & soft storey, extreme soft storey & reported, not enforced \\
\bottomrule
\end{tabularx}
\end{table}
A design is compliant when it satisfies all six enforced provisions \textit{and} the two magnitude limits the design brief states, which are the maximum interstorey drift ratio and the governing AISC 360-16 H1-1 stress ratio. Utilisation means a demand divided by \textit{its own} limit, and the constraint boundary is the region within \ensuremath{\pm}15\% of utilisation 1.0, where every search in this paper stops.

The solver is validated against three independent references. The first uses the two-bay, three-storey frame of Example 1 in \cite{r16}, checked as there for member strength only with no displacement limit. Enumerating our catalogue's beams against W10 columns recovers the design \cite{r16} reports for its linear-analysis cases, W24x62 beams with W10x60 columns at 18.796 kip against 18.792. The result holds with that paper's lateral-load pattern and eleven lighter sections added. Under this paper's full clause set the same design fails E3.4a and the stability limit and sits 4\% over \textit{h}/300, so the seismic clauses matter even on a classic benchmark.

The second check, a direct-stiffness solver that shares no code with ours, reproduces the solver's maximum storey drift on 30 final designs to within 3e-13 when run first order. The third check reproduces AISC's Design Examples v15.1 for the member checks to within 0.08\%, one of them at \textit{F}\textsubscript{y} = 65 ksi, a grade the generator never emits. The remaining simplifications, including those in the Example 1 check, are listed with their measured sizes in Supplementary S1.

\subsection{The reference design}\label{sec:3.3}
The reference is the lightest design an ensemble of optimisers found under a large budget, mined per problem with the same solver and the same closed-form code repair \cite{r40,r41,r42,r43,r44}. Most items were mined by five optimisers at 3,000 evaluations each with two seeds, and the rest by up to seven at 6,000 with three seeds, with the frozen members enforced on retrofit. The reference is the best design found, not a proven optimum: on the 72-problem pool of a strength-only pilot (Supplementary S2), independent chains of one method differ by 42\% at the median. Weights are therefore used to rank configurations.

\subsection{Evaluation protocol}\label{sec:3.4}
Each configuration returns one design per problem, and the solver scores it once. \textit{B} counts the exact analyses a configuration may use before it returns; at \textit{B} = 0 it uses none.

Because configurations end compliant on different problems, weight is compared with a full-denominator curve: for each threshold \textit{t}, the fraction of all items returned compliant at \textit{W}/\textit{W}* \ensuremath{\leq} \textit{t}, where \textit{W}* is the reference weight. Two variants of the search serve as controls. With the solver deciding which candidates to accept, the search shows what its edits can reach. With a tabular surrogate deciding, a gradient-boosted model on hand-made features, it gives a non-language baseline (Supplementary S5.1). General-purpose LLMs are run without tool access under the same design brief, catalogue and scorer.

On the three sizing tasks each building appears at three groupings, so statistics treat the building as the unit: intervals resample buildings and paired tests count them. Each role is trained once and each configuration run once, except the main checker-gated configuration, which was run twice to measure run-to-run spread (Supplementary S5.2). \textit{Retention} is the share of compliant starting designs a search returns still compliant, and a \textit{repair} is a non-compliant starting design returned compliant. A search is named after what decides which of its candidates it accepts, so the checker-gated search accepts what the checker approves. Box~\ref{box:1} lists the configurations of the main tables.

\begin{forgebox}
\refstepcounter{fbox}\label{box:1}
\textbf{Box~\thefbox.} The configurations of the main tables.

\begin{center}\footnotesize
\setlength{\tabcolsep}{3.5pt}
\begin{tabularx}{\linewidth}{@{}>{\hsize=0.837\hsize\raggedright\arraybackslash}X>{\hsize=1.661\hsize\raggedright\arraybackslash}X>{\hsize=0.502\hsize\raggedright\arraybackslash}X@{}}
\toprule
name in the tables & what decides which candidates are accepted & analyses fed back \\
\midrule
general-purpose LLM & nothing: Gemini 3.5 Flash answers the design brief once & none \\
designer, direct generation & nothing: the designer adapter answers the design brief once & none \\
search, designer-gated & the designer, judging its own candidates & none \\
search, checker-gated & the checker, under the rule of Equation~\eqref{eq:2} with \ensuremath{\tau} = 0.9 & none \\
search, solver-gated & the solver; a comparator that uses solver feedback & every candidate \\
\bottomrule
\end{tabularx}\end{center}
Every search starts from the designer's direct generation and uses the same edit set. Other configurations appear only where they answer one question: the general-purpose-LLM experiments of Table~\ref{tab:9} and a tabular-surrogate gate in Supplementary Table S9.

\end{forgebox}
\section{The framework}\label{sec:4}
\begin{figure}[!htbp]
\centering
\includegraphics[width=\textwidth,height=0.82\textheight,keepaspectratio]{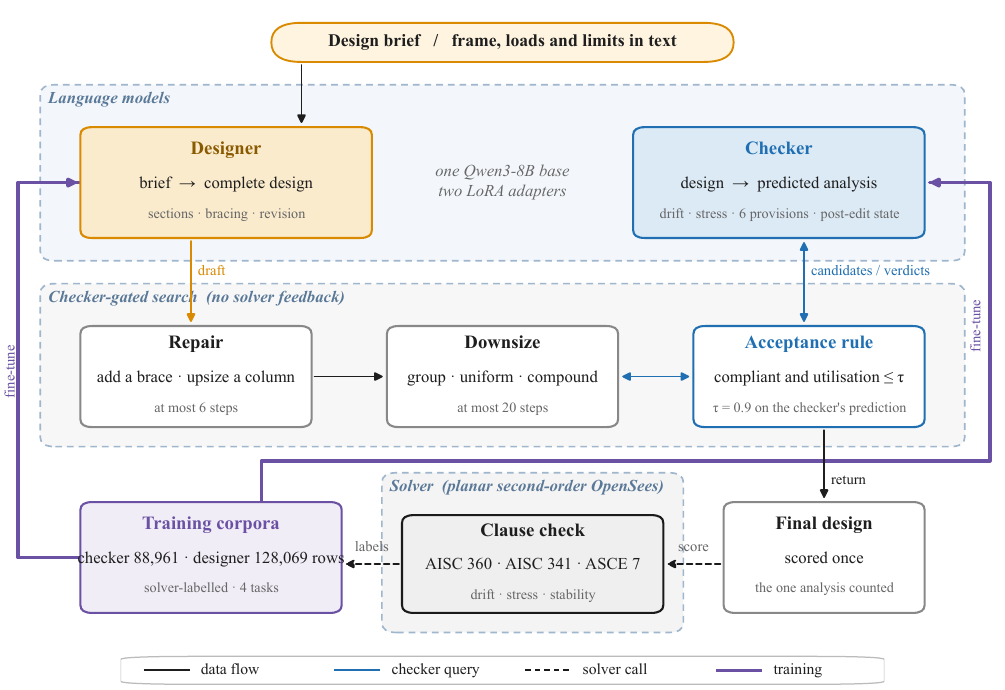}
\caption{The framework. Language models: one Qwen3-8B base carrying two LoRA adapters, the designer and the checker. Checker-gated search: the designer's draft is repaired and then downsized, and every candidate is accepted or rejected on the checker's predictions under the margin \ensuremath{\tau}, with no solver feedback. Solver: the clause check labels the training corpus, including the states a solver-gated search visited on the training pools (12\% of the corpus), and scores the final design once. Dashed arrows are solver calls; the thick violet line is training.}\label{fig:2}
\end{figure}

Figure~\ref{fig:2} shows the arrangement this section specifies. An environment holds the analysis and its clause set, two roles share one base model, and the checker, trained on the solver's output, is what a search consults in place of the solver.

\subsection{The environment and the two roles}\label{sec:4.1}
A state is a complete design, meaning a section for every group and the set of braced cells. An action is an edit that changes the section of one group, steps every group uniformly, or adds, resizes or removes a brace. The observation is the analysis tool's own output, which reports convergence, per-storey drift ratios, per-class stress ratios and total weight, with one \texttt{PASS}/\texttt{FAIL} line per provision and a detail dictionary naming the failing quantity.

The observation withholds the aggregate judgement: whether the design is compliant overall, and by what margin, is left out, and a runtime assertion rejects any observation containing verdict vocabulary. Aggregating provision outcomes into a decision is therefore the model's job, so every compliance decision a search or a filter takes is the model's own. Box~\ref{box:2} shows the design brief, the checker's prompt and the tool's observation for one benchmark problem.

\begin{forgebox}
\refstepcounter{fbox}\label{box:2}
\textbf{Box~\thefbox.} What the model reads and what the tool returns, for benchmark problem q0000c, the frame of Figure~\ref{fig:1}, with the design Gemini 3.5 Flash returned for it on the main benchmark. The checker sees the design brief and the design and is asked for the analysis before any analysis is run; the tool's observation carries raw numbers and per-provision outcomes and no verdict. The design brief prints the \textit{h}/300 drift limit rounded to 0.003; the solver checks 1/300.

\textit{The design brief, as the designer and the checker receive it:}

\begin{lstlisting}
Design a 3-bay, 7-story steel frame (18 ft bays, 13 ft story height) carrying 2.16 kip/ft of uniform gravity load on every beam and a total lateral load of 71 kip distributed over the floors. Inter-story drift must not exceed 0.003 of the story height, and every member stress ratio must be at most 1.00. Use a braced frame. Sections are held constant within each group: 1 beam group(s), 1 column group(s), 1 brace group(s). Minimize total steel weight.
\end{lstlisting}
\textit{The checker prompt, built around that design (the JSON shape it must answer in is abbreviated):}

\begin{lstlisting}
[brief as above]

A candidate design for this frame:
{"beam": ["W16x26"], "braces": ["HSS5x5x3/8"], "bracing": [{"bay": 2, "story": 1, "type": "x"}, {"bay": 2, "story": 2, "type": "x"}, {"bay": 2, "story": 3, "type": "x"}, {"bay": 2, "story": 4, "type": "x"}, {"bay": 2, "story": 5, "type": "x"}, {"bay": 2, "story": 6, "type": "x"}, {"bay": 2, "story": 7, "type": "x"}], "columns": ["W12x72"], "connections": "pinned"}

Predict what a second-order elastic frame analysis would report for it, before any analysis is run. First rank the storeys from worst to best by inter-story drift ratio (1 = the bottom storey). Then give the maximum inter-story drift ratio (dimensionless), the maximum AISC 360 H1-1 interaction ratio among the columns, among the beams, among the braces, and the total steel weight in kips. Then say whether the design passes the strong-column/weak-beam check and the live-load deflection check, and finally whether it satisfies the brief.
Respond with JSON only, in exactly this shape: {"storey_rank": [...], "max_drift_ratio": ..., ...}
\end{lstlisting}
\textit{The observation the real tool returns for that design. The warning line records that the solver models beam-to-column joints as rigid whatever connection type the design declares (Section~\ref{sec:6}):}

\begin{lstlisting}
[FE analysis result]
warning: connections 'pinned' requests a pinned frame; this testbed is moment-frame only and the design was analysed as moment
inter-story drift ratios (story 1: 0.0007, story 2: 0.0010, story 3: 0.0012, story 4: 0.0013, story 5: 0.0013, story 6: 0.0013, story 7: 0.0012); max = 0.0013
stress ratios: columns max 0.608, beams max 0.561, braces max 0.303; overall 0.608
total steel weight = 42.62 kips
provision check P2_brace_slenderness: PASS
provision check P3_strong_column_weak_beam: PASS
provision check P4_stability: PASS
provision check P5_brace_continuity: PASS
provision check P6_live_deflection: PASS
provision check P7_chevron_slenderness: PASS
Analyses remaining: 3.
Revise your design if needed and respond with the complete design JSON only.
\end{lstlisting}
\end{forgebox}
We keep the policy and the checker as separate parameters, following the model-based agents reviewed earlier. They are two LoRA adapters (rank 32, \ensuremath{\alpha} 64) on one frozen Qwen3-8B, so a deployment loads the base once and switches adapters per call \cite{r66}. The designer answers a design brief with a complete design and, when analysis is available, revises from it. The checker answers two kinds of prompt, one asking for the predicted analysis of a given design and the other for the predicted state of a design after a described edit. Because its training began from a checker checkpoint, the designer can answer the checker's prompts too, and a search whose candidates the designer accepts or rejects this way is the designer-gated configuration.

\subsection{Training the checker}\label{sec:4.2}
Three kinds of supervision are drawn from the solver for every task. The four tasks are balanced by token count, and 25\% of the training tokens are design examples so that the checker's checkpoint can later initialise the designer. The aggregate response target is the analysis outcome of a complete design, covering the maximum interstorey drift ratio, per-class stress ratios, total weight and the outcome of each enforced provision. The spatial target is which storey and which member class govern, and the ordering of storeys by response. The action-conditioned target is the state after a described edit, giving the direction and approximate magnitude of the change in the critical responses and which storey now governs. The planners here query the checker on complete candidate designs, so this last output is evaluated but not used. On edits that move the governing storey, the checker holds most of its accuracy on the three tasks with enough such cases (Supplementary Table S7).

Training is supervised throughout, on solver labels and solver-labelled planner states. The checker corpus holds about 89,000 solver-labelled rows, split by building, and the designer is trained from the deployed checker on its own corpus of about 128,000 rows, at a sequence length that fits whole revision episodes (Supplementary Table S4).

The training data are filtered in four ways. Targets that a constant answer would already get right are dropped, and the model learns from written rationales but is never asked to output them. The revision episodes used as teaching examples, in the designer corpus and in the design share of the checker corpus, were written by Gemini 3.5 Flash, and every taught design is re-analysed by the current solver before use. In the designer corpus, text a revision copies unchanged from the previous turn, about three quarters of its tokens, is masked from the loss, so the designer learns from its edits. Designer training stops at a third of its schedule, because longer training cut members to the stress limit, and the stopping point was chosen on the 36-item drift development subset (hyperparameters and the dose-response in Supplementary S3.1).

At planning time the checker is queried on states a fixed corpus never covers: the designer's own drafts and the near-boundary states a search produces by construction. Three rounds of relabelling, in the manner of DAgger \cite{r51}, were therefore run on the drift task. Each round ran a solver-gated search on the training pools and returned the states it visited, labelled by the solver, at a fixed 12\% share. The first two rounds used a uniform downsizing search, and the third used the main search and also kept the candidates it evaluated and rejected. Each round was trained from the checker as it stood before relabelling, on its own states. All results use the checker after the third round, which also initialises the designer (Supplementary S3.2).

\subsection{Planning with the checker}\label{sec:4.3}
The checker is used in one search that receives no solver feedback and in one filter. In both, the only solver result that counts is the score of the single final design, and per-step solver measurements are recorded for evaluation only.

The search starts from the designer's direct-generation design and runs two phases over a small edit set. If the checker judges the starting design non-compliant, a repair phase proposes adding a brace or upsizing one column group and takes the lightest candidate the checker approves, or else the one with the best predicted margin, for up to six steps (eight on retrofit). Once the design is judged compliant, a downsize phase proposes single-group downsizes, a uniform step and one compound move, takes the lightest approved candidate, and stops when none is lighter or after twenty steps. On retrofit the edit set is brace-only.

Written out, the design problem is
\begin{equation}
\text{minimise}\;\; W(x) \;\;\text{over catalogue designs } x, \;\;\text{subject to}\;\; C(x) = 1
\label{eq:1}
\end{equation}
where \textit{W} is the weight and \textit{C}(\textit{x}) = 1 when \textit{x} is compliant in the sense of Section~\ref{sec:3.2}. The checker returns, for a candidate \textit{x}, a predicted compliance flag \textit{\^{c}}(\textit{x}) and a predicted worst utilisation \textit{\^{u}}(\textit{x}), the largest of its predicted drift utilisation and member stress ratios. A candidate is approved when
\begin{equation}
A(x) = 1 \;\;\text{if and only if}\;\; \hat{c}(x) = 1 \;\;\text{and}\;\; \hat{u}(x) \le \tau
\label{eq:2}
\end{equation}
and a downsize step takes
\begin{equation}
x_{k+1} = \operatorname{argmin}\, \{\, W(x') : x' \in N(x_k),\;\; A(x') = 1,\;\; W(x') < W(x_k) \,\}
\label{eq:3}
\end{equation}
where \textit{N}(\textit{x}) is the edit set applied to \textit{x}. The search stops when that set is empty. Equation~\eqref{eq:2} is the search's acceptance rule, and \ensuremath{\tau}, 0.9 throughout, is the one dial along the compliance-weight frontier. Weight is closed-form catalogue arithmetic, and the edit set can get close to the reference: with the solver in place of the checker, the same search comes within a fifth of it on the three sizing tasks (Table~\ref{tab:6}). Box~\ref{box:3} states the procedure.

\begin{forgebox}
\refstepcounter{fbox}\label{box:3}
\textbf{Box~\thefbox.} The checker-gated search. \textit{C} is the checker, \ensuremath{\tau} = 0.9 the utilisation margin, and a candidate is \textit{approved} when \textit{C} predicts it compliant with worst utilisation at most \ensuremath{\tau}. Weight is catalogue arithmetic. No analysis is run inside the procedure.

\begin{lstlisting}
input   design brief b, the designer's direct-generation design d
repair  (at most 6 steps; 8 on retrofit)
        while C predicts d non-compliant:
            candidates = { d + one brace,  d with one column group upsized }
            if some candidate is approved:  d = lightest approved candidate
            else:                           d = candidate with the best predicted margin
downsize (at most 20 steps)
        while C predicts d compliant:
            candidates = { d with one group downsized,  d with every group stepped down,
                           d + one brace with the heaviest column group downsized }
            approved = candidates that are approved and lighter than d
            if approved is empty:  stop
            d = lightest approved candidate
return d                           # the solver scores d once, afterwards
\end{lstlisting}
On retrofit the candidates add, resize or remove braces only, and the downsize phase is capped at 12 steps, a cap no search reached. Replacing \textit{C} with the solver gives the solver-gated comparator; replacing it with the designer or with the tabular surrogate gives the designer-gated and surrogate-gated configurations.

\end{forgebox}
The filter judges another designer's draft once, leaving that designer unchanged. A design predicted compliant is accepted, any other is sent for human review, and a problem sent for review counts as a failure.

Four of the six enforced provisions are closed form in quantities the designer already holds, and a deployment would compute them exactly. Both procedures use the checker alone, so every checker-gated number measures the learned model by itself.

\subsection{Deployment}\label{sec:4.4}
One bf16 base of 16 GB and two adapters under 200 MB each serve every role on a single RTX 3090. A checker call takes a median 19.4 s and one exact analysis 1.4 ms, both timed in the pilot, the call in int8 on an RTX 5070 Ti workstation. Cost is therefore counted in analyses, and every results table states how many were spent.

\subsection{One problem, end to end}\label{sec:4.5}
\begin{figure}[!htbp]
\centering
\includegraphics[width=\textwidth,height=0.82\textheight,keepaspectratio]{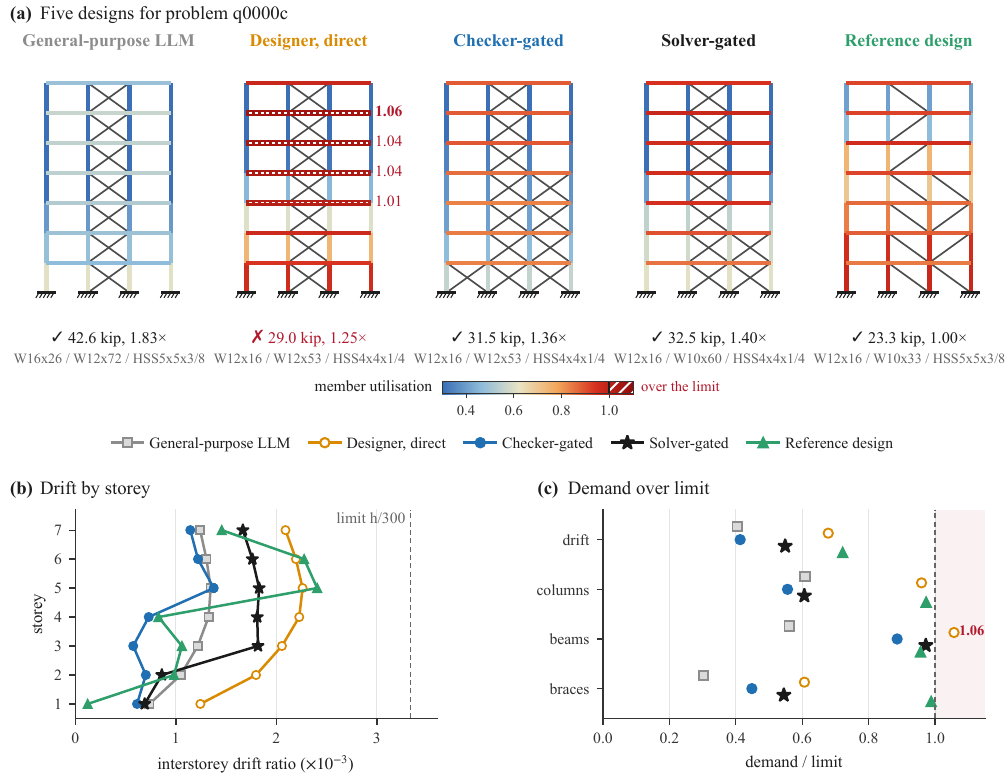}
\caption{One benchmark problem through every configuration (q0000c). (a) the five designs, members coloured by utilisation on the scale of Figure~\ref{fig:1}, with the solver's verdict, weight and ratio to the reference design. (b) interstorey drift by storey against the design brief's limit. (c) demand over limit for drift and for each member class; a red marker exceeds 1.0.}\label{fig:3}
\end{figure}

Figure~\ref{fig:3} and Table~\ref{tab:4} follow benchmark item q0000c, the frame of Figure~\ref{fig:1} and Box~\ref{box:2}, through every configuration. The designer's direct generation is the lightest final design and fails on beam stress. The checker-gated search repairs it by adding braces and stops at the first design it predicts compliant, one step after the solver's verdict had already turned. Repair is the step that adds weight, so the search ends 2.5 kip heavier than the failing design it started from, 1.0 kip lighter than the solver-gated search and 11.1 kip lighter than Gemini's design.

\begin{table}[!htbp]
\caption{The five designs of Figure~\ref{fig:3} for benchmark problem q0000c, one section per member type.}\label{tab:4}
{\footnotesize\noindent \textit{Note to Table~\ref{tab:4}.} The frame is three bays of 18 ft and seven storeys of 13 ft. Weight ratios are to the reference design, and the verdict is the solver's under the full clause set. Over the five repair steps the checker's predicted worst utilisation runs 1.06, 1.04, 1.02, 1.01 and 0.95.\par}\smallskip
\scriptsize
\setlength{\tabcolsep}{2.0pt}
\begin{tabularx}{\linewidth}{@{}>{\hsize=1.812\hsize\raggedright\arraybackslash}X>{\hsize=0.838\hsize\raggedright\arraybackslash}X>{\hsize=0.946\hsize\raggedright\arraybackslash}X>{\hsize=1.271\hsize\raggedright\arraybackslash}X>{\hsize=0.838\hsize\raggedright\arraybackslash}X>{\hsize=0.838\hsize\raggedright\arraybackslash}X>{\hsize=0.729\hsize\raggedright\arraybackslash}X>{\hsize=0.729\hsize\raggedright\arraybackslash}X>{\hsize=0.838\hsize\raggedright\arraybackslash}X>{\hsize=1.162\hsize\raggedright\arraybackslash}X@{}}
\toprule
design & beams & columns & braces & braced cells & weight (kip) & \textit{W}/\textit{W}* & max drift / limit & max stress ratio & verdict \\
\midrule
general-purpose LLM (Gemini 3.5 Flash) & W16x26 & W12x72 & HSS5x5x3/8 & 7 & 42.6 & 1.83\ensuremath{\times} & 0.40 & 0.61 & compliant \\
designer, direct generation & W12x16 & W12x53 & HSS4x4x1/4 & 7 & 29.0 & 1.25\ensuremath{\times} & 0.68 & 1.06 & not compliant \\
search, checker-gated & W12x16 & W12x53 & HSS4x4x1/4 & 12 & 31.5 & 1.36\ensuremath{\times} & 0.41 & 0.89 & compliant \\
search, solver-gated & W12x16 & W10x60 & HSS4x4x1/4 & 9 & 32.5 & 1.40\ensuremath{\times} & 0.55 & 0.97 & compliant \\
reference design & W12x16 & W10x33 & HSS5x5x3/8 & 11 & 23.3 & 1.00\ensuremath{\times} & 0.72 & 0.99 & compliant \\
\bottomrule
\end{tabularx}
\end{table}
\section{Results}\label{sec:5}
\subsection{Judgement before analysis: the checker against general-purpose LLMs}\label{sec:5.1}
This section measures the gap before any planning is introduced: each model is asked whether a design complies before any analysis is run, and Table~\ref{tab:5} splits its answers by the solver's verdict.

On candidates a general-purpose LLM wrote itself, the gap is large and one-sided. Gemini 3.5 Flash wrote five candidate designs for every benchmark problem and then judged them, and the deployed checker judged the same candidates (the selection experiment of Section~\ref{sec:5.2}). On every task Gemini calls roughly two fifths to a half of its own non-compliant candidates compliant, while the checker accepts a sixth or fewer, and almost none on unbraced. The checker also accepts more of the compliant candidates on the three sizing tasks, with Gemini slightly ahead on retrofit.

\begin{table}[!htbp]
\caption{Judgement before analysis, without tool access: the share of designs each model accepts as compliant, split by the solver's verdict.}\label{tab:5}
\scriptsize
\setlength{\tabcolsep}{2.0pt}
\begin{tabularx}{\linewidth}{@{}>{\hsize=1.137\hsize\raggedright\arraybackslash}X>{\hsize=0.962\hsize\raggedright\arraybackslash}X>{\hsize=1.102\hsize\raggedright\arraybackslash}X>{\hsize=0.706\hsize\raggedright\arraybackslash}X>{\hsize=1.094\hsize\raggedright\arraybackslash}X@{}}
\toprule
designs judged (non-compliant / compliant) & non-compliant accepted: checker & non-compliant accepted: general-purpose LLM & compliant accepted: checker & compliant accepted: general-purpose LLM \\
\midrule
strength, Gemini's own candidates (471 / 239) & \textbf{12.5\%} & 53.3\% & \textbf{86.2\%} & 79.9\% \\
drift, Gemini's own candidates (493 / 212) & \textbf{13.4\%} & 49.9\% & \textbf{86.3\%} & 82.5\% \\
unbraced, Gemini's own candidates (412 / 98) & \textbf{0.7\%} & 42.2\% & \textbf{69.4\%} & 57.1\% \\
retrofit, Gemini's own candidates (202 / 33) & \textbf{15.8\%} & 51.5\% & 75.8\% & \textbf{81.8\%} \\
\bottomrule
\end{tabularx}
\par\smallskip{\footnotesize\noindent \textit{Note to Table~\ref{tab:5}.} The four task rows are the candidates of the selection experiment of Table~\ref{tab:9} whose self-check parsed. The general-purpose LLM there is Gemini 3.5 Flash judging its own candidates at temperature 0, and the checker is the deployed one. Bold marks the better value in each pair. A balanced probe against Claude Opus 5 also favours the checker (Supplementary S4).\par}
\end{table}
\subsection{The checker as a reviewer of a general-purpose LLM's drafts}\label{sec:5.2}
The checker raises how often a general-purpose LLM's designs comply, on every task and in both ways it can be used (Table~\ref{tab:9}). Two experiments, pre-registered before they ran, give Gemini 3.5 Flash, which has no analysis to consult, the deployed checker as its only source of structural judgement (Supplementary S6). In the first, Gemini writes five candidate designs per problem, and either Gemini's own check or the checker picks the lightest it judges compliant. In the second, Gemini revises one draft for three rounds, reading either its own check or the checker's predicted analysis, which carries numbers and per-provision outcomes but no overall verdict. In both, a problem with no accepted design is sent for review and counts as a failure, and the solver scores each delivered design once.

Chosen by the checker, 48.6\% of strength problems end compliant against 30.6\% for Gemini's own choice, and revised against the checker's predictions, 59.7\% against 32.6\%. The difference lies in the self-check. Gemini's own check accepts about half of its non-compliant designs, so its self-revision rarely sends a problem for review and often delivers a design that fails, while the checker's stricter acceptance sends between 31 and 73 problems per task for review in the revision experiment.

Revision against the real analysis, which ends compliant on 66--93\% of problems, remains the upper bound.

\begin{table}[!htbp]
\caption{Gemini 3.5 Flash as the designer with no analysis: share of all problems delivered compliant when the checker or Gemini itself selects among five candidates, and when Gemini revises against the checker's predictions or its own check. The last column revises against the real analysis.}\label{tab:9}
\footnotesize
\setlength{\tabcolsep}{3.5pt}
\begin{tabularx}{\linewidth}{@{}>{\hsize=1.569\hsize\raggedright\arraybackslash}X>{\hsize=0.866\hsize\raggedright\arraybackslash}X>{\hsize=0.866\hsize\raggedright\arraybackslash}X>{\hsize=0.866\hsize\raggedright\arraybackslash}X>{\hsize=0.866\hsize\raggedright\arraybackslash}X>{\hsize=0.966\hsize\raggedright\arraybackslash}X@{}}
\toprule
task & select: Gemini & select: checker & revise: Gemini & revise: checker & revise: real analysis \\
\midrule
strength (144) & 30.6\% & \textbf{48.6\%} & 32.6\% & \textbf{59.7\%} & 93.1\% \\
drift (144) & 25.7\% & \textbf{47.2\%} & 29.2\% & \textbf{45.8\%} & 75.7\% \\
unbraced (102) & 18.6\% & \textbf{30.4\%} & 21.6\% & \textbf{37.3\%} & 90.2\% \\
retrofit (47) & 8.5\% & \textbf{21.3\%} & 0.0\% & \textbf{27.7\%} & 66.0\% \\
\bottomrule
\end{tabularx}
\par\smallskip{\footnotesize\noindent \textit{Note to Table~\ref{tab:9}.} Both experiments were registered before they ran. Within each experiment the two choosers or reviewers act on the same candidates or the same draft, so the comparison is paired. Building-clustered 95\% intervals on the checker's advantage exclude zero on every task in both experiments, from +11.8 to +21.5 points for selection and from +15.7 to +27.7 points for revision. Bold marks the checker's column in each experiment.\par}
\end{table}
\subsection{Search without solver feedback}\label{sec:5.3}
\begin{figure}[!htbp]
\centering
\includegraphics[width=\textwidth,height=0.82\textheight,keepaspectratio]{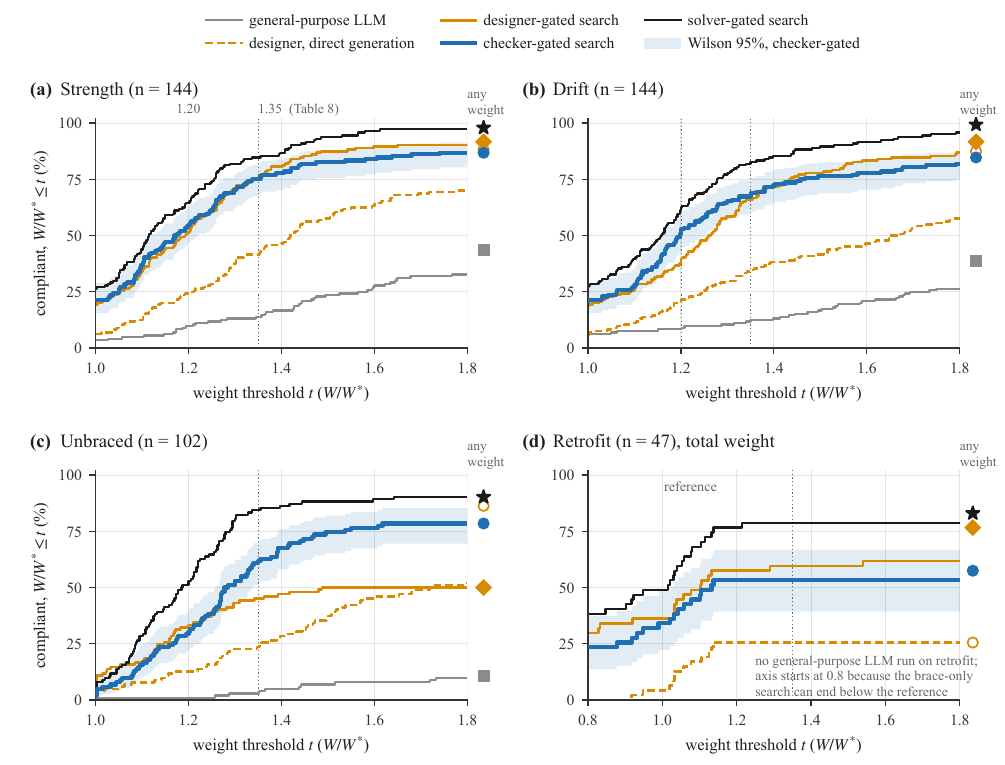}
\caption{The full-denominator curve on each task: the share of all items a configuration returns compliant at W/W* \ensuremath{\leq} t, as the threshold t grows. Every configuration starts from the same direct-generation designs. The dotted lines are the 1.20 and 1.35 thresholds that Table~\ref{tab:7} reports, and the markers at the right edge are the compliance at any weight that Table~\ref{tab:6} reports. Orange is the designer, blue the checker, black the solver and grey the general-purpose LLM; the band is the Wilson 95\% interval of the checker-gated search. On retrofit, weight is total frame weight against the fixed-member reference, whose value is the dashed line.}\label{fig:4}
\end{figure}

With no solver feedback, the checker-gated search ends at nearly the solver-gated median weight of compliant designs on strength and drift, and most of the way there on unbraced, while returning fewer designs compliant (Table~\ref{tab:6} and Figure~\ref{fig:4}). Every configuration starts from the designer's own direct-generation designs and differs only in what accepts or rejects its candidates: the designer judging its own candidates, the checker, or the solver. The solver-gated comparator uses solver feedback, so it shows what the edit set can reach.

\begin{table}[!htbp]
\caption{Search results on the frozen benchmark: compliant share and median weight ratio of each configuration, from the same direct-generation designs. Only the solver-gated column uses solver feedback.}\label{tab:6}
\scriptsize
\setlength{\tabcolsep}{2.0pt}
\begin{tabularx}{\linewidth}{@{}>{\hsize=0.709\hsize\raggedright\arraybackslash}X>{\hsize=1.218\hsize\raggedright\arraybackslash}X>{\hsize=0.854\hsize\raggedright\arraybackslash}X>{\hsize=1.146\hsize\raggedright\arraybackslash}X>{\hsize=1.073\hsize\raggedright\arraybackslash}X>{\hsize=1.000\hsize\raggedright\arraybackslash}X@{}}
\toprule
task & general-purpose LLM & designer, direct generation & search, designer-gated & search, checker-gated & search, solver-gated \\
\midrule
strength 144 & 44\% @ 1.47\ensuremath{\times} & 88\% @ 1.36\ensuremath{\times} & 92\% @ 1.17\ensuremath{\times} & 87\% @ 1.13\ensuremath{\times} & 98\% @ 1.11\ensuremath{\times} \\
drift 144 & 39\% @ 1.56\ensuremath{\times} & 88\% @ 1.52\ensuremath{\times} & 92\% @ 1.24\ensuremath{\times} & 85\% @ 1.16\ensuremath{\times} & 99\% @ 1.16\ensuremath{\times} \\
drift, test 108 & 43\% @ 1.50\ensuremath{\times} & 87\% @ 1.38\ensuremath{\times} & 93\% @ 1.21\ensuremath{\times} & 84\% @ 1.14\ensuremath{\times} & -- \\
unbraced 102 & 11\% @ 1.44\ensuremath{\times} & 86\% @ 1.57\ensuremath{\times} & 50\% @ 1.15\ensuremath{\times} & 78\% @ 1.25\ensuremath{\times} & 90\% @ 1.17\ensuremath{\times} \\
retrofit 47 & -- & 26\% @ 1.04\ensuremath{\times} & 77\% @ 1.03\ensuremath{\times} & 57\% @ 0.93\ensuremath{\times} & 83\% @ 0.90\ensuremath{\times} \\
\bottomrule
\end{tabularx}
\par\smallskip{\footnotesize\noindent \textit{Note to Table~\ref{tab:6}.} Compliance is over all items of the task. Weight is the median ratio to the reference design over each configuration's own compliant final designs. Those subsets differ between configurations, so weight is descriptive here and Table~\ref{tab:7} carries the cross-configuration comparison. Of the 479 frozen items, 437 are scored. Unbraced is reported on the 102 items clean of the checker's corpus, and on the 42 set aside the checker-gated search does better, 83\% @ 1.19\ensuremath{\times} against 93\% for the solver-gated search (Supplementary S2.1). On retrofit the search is brace-only, and weight is total frame weight against the fixed-member reference. That reference exists for 41 of the 47 items and covers all 27 compliant final designs. The general-purpose LLM is Gemini 3.5 Flash, generating directly. Wilson 95\% intervals on the designer's direct generation are strength [82, 92], drift [81, 92], unbraced [78, 92] and retrofit [15, 40].\par}
\end{table}
Compliance and weight trade against each other, so neither column ranks the configurations alone. Table~\ref{tab:7} puts both on one axis by counting, over all items, the designs returned compliant at or below a weight threshold, so an infeasible final design is credited at no threshold.

\begin{table}[!htbp]
\caption{Share of all items returned compliant within 1.20 and 1.35 times the reference weight. The best value without solver feedback in each column is in bold.}\label{tab:7}
\footnotesize
\setlength{\tabcolsep}{3.5pt}
\begin{tabularx}{\linewidth}{@{}>{\hsize=1.512\hsize\raggedright\arraybackslash}X>{\hsize=0.903\hsize\raggedright\arraybackslash}X>{\hsize=0.805\hsize\raggedright\arraybackslash}X>{\hsize=0.899\hsize\raggedright\arraybackslash}X>{\hsize=0.881\hsize\raggedright\arraybackslash}X@{}}
\toprule
configuration & strength 144 & drift 144 & unbraced 102 & retrofit 47 \\
\midrule
general-purpose LLM & 9.7 / 13.9\% & 8.3 / 12.5\% & 1.0 / 2.9\% & -- \\
designer, direct generation & 24.3 / 41.7\% & 21.5 / 34.7\% & 12.7 / 23.5\% & 25.5 / 25.5\% \\
search, designer-gated & 51.4 / \textbf{75.7\%} & 39.6 / 66.0\% & \textbf{33.3} / 45.1\% & \textbf{57.4 / 59.6\%} \\
search, checker-gated & \textbf{54.9} [43.8, 65.3] / 75.0\% & \textbf{52.8} [43.1, 62.5] / \textbf{68.8\%} & 30.4 [20.6, 41.2] / \textbf{61.8\%} & 53.2 [38.3, 68.1] / 53.2\% \\
search, solver-gated (comparator) & 64.6 / 84.7\% & 62.5 / 82.6\% & 52.9 / 84.3\% & 76.6 / 78.7\% \\
\bottomrule
\end{tabularx}
\par\smallskip{\footnotesize\noindent \textit{Note to Table~\ref{tab:7}.} Intervals are 95\% and resample buildings. Retrofit thresholds are on total frame weight. Two of its 27 compliant final designs weigh 2.8 and 2.5 times the reference, so its 1.20 column reads 53.2\% against the 57\% compliance of Table~\ref{tab:6}. A tabular-surrogate gate is scored on the same metric in Supplementary Table S9. Paired sign tests by building at 1.20\ensuremath{\times}, checker-gated against designer-gated, give drift 19 to 5 (\textit{p} = 0.007), strength 12 to 6 (\textit{p} = 0.24), unbraced 8 to 10 (\textit{p} = 0.81) and retrofit 4 to 6 (\textit{p} = 0.75).\par}
\end{table}
On this metric the checker-gated search is significantly ahead of the designer-gated search on drift; on the other tasks a paired test by building finds no significant difference (note to Table~\ref{tab:7}).

The checker recovers most of the removable weight, and what it gives up is compliance. It keeps most of the compliant starting designs, where the solver-gated search keeps all of them, and, across the three sizing tasks, repairs 18 of the 49 that began non-compliant.

On retrofit, the brace-only search more than doubles the share of compliant retrofits with no analysis, keeps every compliant starting design, and returns compliant designs at a median 0.93 times the fixed-member reference. The ratio can fall below 1 because beams and columns are frozen and identical in both, and these retrofits add less brace steel than the reference, a median 0.75 times. The limit here is the acceptance decision: with the solver deciding, the same moves repair 27 of the 35 non-compliant starting designs, with the designer 24 and with the checker 15.

What makes the search return compliant frames is the margin. Approval requires more than a predicted pass: the predicted worst utilisation must also stay at or below \ensuremath{\tau}, which keeps the search away from the constraint boundary where the checker is least reliable. The rule has the shape of a thresholded feasibility constraint in constrained Bayesian optimisation, which admits a candidate only when its probability of feasibility clears a declared level \cite{r71} or weights the acquisition by that probability \cite{r72}. The offset is needed because the checker's error grows along a search: on the drift test split the solver rejects 3\% of the first steps the checker accepts and 14\% of the twentieth, a trend that also reflects later steps sitting closer to the boundary (Supplementary Table S8).

Without the margin, compliance drops sharply. With approval left to the predicted compliance bit alone (\ensuremath{\tau} = 1.0), the identical search's final-design compliance falls from 86.8\% to 64.6\% on strength and from 84.7\% to 56.9\% on drift. Across the two tasks, 72 problems are returned compliant with the margin and not without it, and none the other way (paired counts in Supplementary S5.3). The designs returned without the margin are 5\% lighter, which is the trade the margin makes.
\subsection{Where the checker stops being calibrated}\label{sec:5.4}
The checker stays calibrated inside an operating envelope of its training distribution. Beyond it, the checker still orders designs by their response, while its calibration degrades as the member-level mechanics move away from those it was trained on. Every item scored so far comes from one generator, so we locate that envelope by pushing one axis at a time. Nineteen pools of three frames each, fifty-seven frames in all, move a single quantity away from the training range while everything else stays at the training centre: \textit{F}\textsubscript{y} 50 ksi, fixed bases, a uniform storey stack, a single uniform dead load and a non-zero live load. The two in-range levels on each axis serve as controls.

The measured quantity is the one an absolute acceptance rule depends on. For each frame, a probe is built from catalogue designs of known solver truth, balanced compliant against non-compliant, and the checker is asked the forward-prediction question of Box~\ref{box:2}. The calibration ratio is the median of the solver's worst utilisation over the checker's. A ratio of 1.4, for example, means the true utilisation is 40\% higher than predicted, so the checker reports designs as safer than they are, the direction an acceptance rule cannot absorb.

\begin{table}[!htbp]
\caption{Out-of-distribution test of the deployed checker: calibration, ordering and false acceptance as one design quantity is pushed out of the training range.}\label{tab:10}
\footnotesize
\setlength{\tabcolsep}{3.5pt}
\begin{tabularx}{\linewidth}{@{}>{\hsize=0.968\hsize\raggedright\arraybackslash}X>{\hsize=0.866\hsize\raggedright\arraybackslash}X>{\hsize=0.768\hsize\raggedright\arraybackslash}X>{\hsize=1.263\hsize\raggedright\arraybackslash}X>{\hsize=0.970\hsize\raggedright\arraybackslash}X>{\hsize=1.164\hsize\raggedright\arraybackslash}X@{}}
\toprule
axis & trained to & pushed to & calibration ratio & ordering & false acceptance \\
\midrule
in-range control levels & --- & --- & \textbf{0.99 -- 1.03} & \textbf{0.98 -- 0.99} & \textbf{0 -- 3\%} \\
bay count & 4 & 6, 8 & \textbf{1.03, 1.06} & 0.99, 0.97 & 7\%, 0\% \\
dead load & 1.6 kip/ft & 2.4, 3.6, 5.0 & 1.12, 1.46, 2.64 & 0.98, 0.95, 0.89 & 7\%, 17\%, 18\% \\
storey count & 12 & 16, 20, 24 & 1.37, 1.84, 2.37 & 0.95, 0.94, 0.90 & 18\%, 28\%, 24\% \\
span & 30 ft & 36, 42, 48 ft & 1.60, 1.85, 2.45 & 0.98, 0.94, 0.92 & 10\%, 30\%, 33\% \\
\bottomrule
\end{tabularx}
\par\smallskip{\footnotesize\noindent \textit{Note to Table~\ref{tab:10}.} One axis moves per row group. Each frame has 20 designs, about 60 usable per level. Ordering is the rank correlation of predicted on true utilisation, and false acceptance is the share of non-compliant designs called compliant. Ten compliant designs per frame took 22 to 93 catalogue draws inside the training range and 218 to 400 at the 48 ft span and the 5.0 kip/ft load. One frame at 5.0 kip/ft yielded nine.\par}
\end{table}
The axes separate on a physical distinction. Adding bays adds more of the same layout, with member lengths, spans and local mechanics unchanged, and the calibration holds over a doubling. Span changes the mechanics of every member, since moment grows with the square of the length and slenderness and the bracing requirement grow with it, and the calibration is already lost at a fifth beyond the trained range. Storey count drives the second-order effect and the accumulation of drift, and the calibration fails at a third beyond. Ordering holds throughout: the rank correlation stays at or above 0.89 at all nineteen levels, including those where the calibration ratio is worst. Outside the training range the checker still ranks designs correctly, but its utilisation values drift (Table~\ref{tab:10}).

Yield strength is a variable the checker was never shown: every generated problem carries \textit{F}\textsubscript{y} = 50 ksi, the grade current practice specifies for wide-flange shapes, and the design brief leaves it unstated, although it enters every capacity in the clause set. To separate it from geometry, the three in-distribution control frames were rebuilt with one property changed at a time and the design brief copied verbatim, so the prompt the checker reads is identical across the first four rows of Table~\ref{tab:11}, and only the solver's answer moves.

\begin{table}[!htbp]
\caption{The same probe under one changed variable, against three frames from the steel-frame optimisation literature.}\label{tab:11}
\footnotesize
\setlength{\tabcolsep}{3.5pt}
\begin{tabularx}{\linewidth}{@{}>{\hsize=1.449\hsize\raggedright\arraybackslash}X>{\hsize=0.708\hsize\raggedright\arraybackslash}X>{\hsize=1.104\hsize\raggedright\arraybackslash}X>{\hsize=0.789\hsize\raggedright\arraybackslash}X>{\hsize=0.951\hsize\raggedright\arraybackslash}X@{}}
\toprule
probe & designs & calibration ratio & accuracy & false acceptance \\
\midrule
in distribution, design brief silent on grade & 90 & \textbf{0.97 / 1.01 / 0.97} & \textbf{100\%} & \textbf{0\%} \\
pinned bases only & 90 & 0.98 / 1.00 / 0.96 & 99\% & 2\% \\
zero live load only & 90 & 0.97 / 1.01 / 0.97 & 100\% & 0\% \\
\textit{F}\textsubscript{y} 36 ksi only & 90 & 1.24 / 1.39 / 1.33 & 92\% & 16\% \\
\textit{F}\textsubscript{y} 36 ksi, design brief states the grade & 90 & 1.25 / 1.38 / 1.33 & 92\% & 16\% \\
three published frames & 55 & 1.91 / 2.71 / 1.79 & 85\% & 30\% \\
\bottomrule
\end{tabularx}
\par\smallskip{\footnotesize\noindent \textit{Note to Table~\ref{tab:11}.} Rows two to four change one property of the in-distribution control frames. The published frames include Examples 1 and 3 of \cite{r16} and lie outside the generator on several axes at once. The checker is the deployed one, and accuracy is the share of designs whose compliance it calls correctly. At the deployed operating point, neither the pipeline nor any of the three general-purpose LLMs tested (Gemini 3.5 Flash, Claude Opus 5 and Claude Sonnet 5) returns any of the three published frames compliant.\par}
\end{table}
Base fixity and live load cost nothing on their own. On three frames per probe, a lower grade alone produces about half the false acceptance of the published frames, 16 of their 30 points, and its calibration ratio is close to what the grades predict: 50 over 36 is 1.39, and the measured mean is 1.32 (Table~\ref{tab:11}).

The checker ignores the grade even when the design brief states it (fifth row), because the grade never varied in training.

The result is an operating envelope, one limit per design quantity.

\begin{quote}
2 to 8 bays, 4 to 12 storeys, spans to 30 ft, dead load to about 2.4 kip/ft, A992 steel (\textit{F}\textsubscript{y} = 50 ksi), fixed bases.
\end{quote}

Every level pushes its axis upward, so the envelope gives an upper limit on each quantity.

\section{Discussion and limitations}\label{sec:6}
The cost this work targets is the engineer's time in setting an analysis up, more than the computer's time in running it. Vamvatsikos and Cornell made the same observation for nonlinear dynamic analysis of steel frames, concluding that setting the model up ``can now be expected to take substantially more (human) time than doing the analysis, while computer time is becoming an ever-cheaper commodity'' \cite{r68}. A design brief arrives in words, and the checker judges a design before anyone has built a model of it. Its most direct use is in review: an office that receives drafts it did not write can screen them with the checker and send only the doubtful ones to an engineer. Where analysis time itself binds, as in response-history analysis of tall buildings or in reliability loops, a judgement made before analysis would be worth more.

The search shows that a learned check can make the decisions of a design loop without an analysis; only the final design is analysed, once, to confirm it. The cheap solver is what makes these measurements exact, since every design the search returns is scored against the full analysis.

Where the solver can be called, its verdict stays final, and revision against the real analysis stays ahead of revision against the checker. The checker and the solver are complements: the checker proposes and screens, and the solver confirms.

The results have three limitations. First, the clause set is a subset of the code, and the testbed is planar. Flexural members are assumed braced against lateral-torsional buckling, the solver treats every joint as fully restrained, and web shear, out-of-plane buckling of the X-brace at its crossing and sway buckling of moment-frame columns are left unchecked. Extending the clause set and moving to three-dimensional frames is the most direct way to bring the testbed closer to practice. Second, each role was trained once and every benchmark comes from one problem generator, so the rates reported here are rates on one family of frames. The margin and the checker checkpoint were chosen with drift test items in view, so the drift results may be optimistic. A repeat of the main configuration moved the results by less than the differences reported here, but a benchmark drawn from an independent generator, or from published design examples, would give a cleaner test of transfer. Third, retrofit is the weakest task, because the checker was trained on drift search states, and the general-purpose LLM that supplied the reviewed drafts also wrote the checker's teacher episodes. Training the checker on retrofit states and reviewing drafts from other models are the obvious next experiments.

\section{Conclusions}\label{sec:7}
Language models are increasingly able to drive structural analysis tools and to read what those tools return, yet they remain unreliable at predicting structural consequences before the tool has run. We treated the code-checking analysis as an environment and learned a world model of it, the checker. On a general-purpose LLM's own candidates, the checker accepts far fewer non-compliant designs than the LLM's own check does, on all four tasks. As a reviewer of that LLM's drafts, its predictions raise the share delivered compliant on all four tasks, whether they select among the drafts or guide their revision, with revision against the real analysis as the upper bound. Consulted in place of the solver, it decides which candidates a material-removal search accepts, and with no analysis fed back the search returns frames satisfying the enforced clause set on most problems, near a reference mined by an ensemble of optimisers. The solver-gated search still delivers more compliant frames, most clearly on retrofit. One learned prediction, made before any analysis, can therefore serve both as a reviewer of drafts and as the acceptance test of a search.

\section*{Declarations}
\noindent \textbf{CRediT author contributions.} Mingyu Li: Conceptualisation, Methodology, Software, Investigation, Data curation, Formal analysis, Visualisation, Writing - original draft. Ruda Zhang: Conceptualisation, Supervision, Writing - review and editing.

\noindent \textbf{Declaration of competing interest.} The authors declare no known competing financial interests or personal relationships that could have appeared to influence the work reported in this paper.

\noindent \textbf{Declaration of generative AI and AI-assisted technologies in the writing process.} During the preparation of this work the authors used Claude (Anthropic) in order to assist with code development and language editing. After using this tool, the authors reviewed and edited the content as needed and take full responsibility for the content of this manuscript.

\noindent \textbf{Funding.} This research received no specific grant from any funding agency in the public, commercial or not-for-profit sectors.

\noindent \textbf{Data and code.} The engine, the clause set, the benchmark manifest with its reference designs, the starting designs and every delivered design of every arm, the per-item results behind each table, the out-of-distribution pools of Section~\ref{sec:5.4}, the independent solver and the AISC cross-check, the command-line tool and the STAAD exporter are held in one repository, together with the run ledger and a claim index that maps each result in this paper to the ledger row and output files that produced it. Adapter weights are the two LoRA adapters shown in Figure~\ref{fig:2} and are released separately from the code, since the training-run directories they come from are several gigabytes each. The repository, including the claim index that maps every result to its ledger row and output files, the pre-stated rules and the extended technical record, will be made public when the paper is published.

\end{document}